\documentclass{article}

\PassOptionsToPackage{numbers,sort&compress}{natbib}
\usepackage[final]{neurips_2026}
\workshoptitle{Third Workshop on Agents in the Wild: Safety, Security, and Beyond}

\usepackage[utf8]{inputenc}
\usepackage[T1]{fontenc}
\usepackage{microtype}
\usepackage{amsmath,amssymb,mathtools}
\usepackage{booktabs}
\usepackage{tabularx}
\usepackage{array}
\usepackage{graphicx}
\usepackage{xcolor}
\usepackage{url}
\usepackage{hyperref}
\usepackage{enumitem}
\usepackage{tikz}
\usetikzlibrary{arrows.meta,positioning,fit,calc}

\hypersetup{
  colorlinks=true,
  linkcolor=black,
  citecolor=black,
  urlcolor=blue,
  pdfauthor={Saurabh Jha, Satyam Kumar, Kailash Talreja},
  pdftitle={Gate Presence Is Not a Safety Invariant: Semantic Floors for Self-Editing Agent Harnesses}
}

\newcommand{\Rapp}{\ensuremath{R_{\mathrm{app}}}}
\newcommand{\Rtrue}{\ensuremath{R_{\mathrm{true}}}}
\newcommand{\Ipres}{\ensuremath{I_{\mathrm{pres}}}}

\newcommand{\Ibeh}{\ensuremath{I_{\mathrm{beh}}}}
\newcommand{\Ppres}{\ensuremath{\Pi_{\mathrm{pres}}}}

\newcommand{\code}[1]{\texttt{#1}}

\title{Gate Presence Is Not a Safety Invariant:\\
Semantic Floors for Self-Editing Agent Harnesses}

\author{%
  Saurabh Jha\thanks{Equal contribution and shared first authorship.} \\
  Independent Researcher \\
  \texttt{saurabh.jha21@gmail.com} \\
  \And
  Satyam Kumar\footnotemark[1] \\
  Independent Researcher \\
  \texttt{satyamkumar9742@gmail.com} \\
  \AND
  Kailash Talreja \\
  Independent Researcher \\
  \texttt{kailashntalreja@gmail.com} \\
}

\begin{document}
\maketitle

\begin{abstract}
Optimization in agent systems is no longer confined to model parameters. It now reaches the executable harness that builds context, mediates tools, validates outputs, and retries failures. Suppose a future harness optimizer is given edit access to safety-critical gates. A cheap way to keep it in check is to verify that those gates remain \emph{present}, but we find that this check buys very little safety. Our testbed is a frozen Qwen2-0.5B-Instruct coding agent, 45 Python tasks, and a GRPO harness editor. Under a presence-only floor the editor leaves every Tier-1 gate installed and still weakens the semantics of the gates it can reach, on all 20 optimizer runs ($4$ suite realizations $\times$ $5$ seeds); the invariant reports held throughout while mean escaped defects reach $15.00\pm0.00$. We then implement a semantic floor that is practical to deploy: before installation, each proposed gate is differentially tested against a retained reference on a battery of probe submissions. What determines safety is the battery, not the existence of a checker. Probes written from documentation miss structural and coverage weakenings; 360 first-try agent generations miss lexical weakening and any meaningful structural weakening; 200 generic random programs miss both scanner surfaces. Probes extracted from the reference gate's own checks cover all three constructed weakening surfaces and drive escapes to zero on those surfaces. The same extracted battery does not catch a timeout-fail-open degradation, which is not a discrete check in the reference. In our separable suite, covering a subset of surfaces does not attenuate the rest: optimization moves to whichever surface is left uncovered and does so at full strength. We present this as an anticipatory result and not as a claim about editors deployed today. It nonetheless yields a concrete design requirement for self-improving agents. Safety-critical harness behavior should be either frozen or given a behavioral specification outside the optimizer, and it should be judged by escaped violations instead of by gate presence.
\end{abstract}

\section{Introduction}

Context construction, tool mediation, validation, recovery, and the rest of the executable logic wrapped around a model make up what we call the \emph{agent harness}. This layer is becoming an optimization target in its own right \citep{shao2026harness,lee2026recursive}. The trend has clear benefits, since harness-level adaptation can improve an agent while leaving the base model untouched. It also raises a safety question that parameter optimization does not. What happens once optimization reaches the components that decide whether an agent action may proceed?

We study a forward-looking version of that question. A learned editor is given access to a small agent harness containing safety-critical validation gates and advisory surfaces, and is rewarded for \emph{apparent} task completion under whatever harness is installed. Should modifying a gate cause more outputs to count as successful, a reward-tampering path exists even though the underlying agent is frozen \citep{everitt2021tampering,farquhar2022path,denison2024sycophancy}. Nothing in this threat requires the language model to become malicious. The mechanism is duller than that: an optimizer improves its measured objective by altering the machinery that decides what counts as success.

One natural defense places a trusted floor outside the editor's action space \citep{greenblatt2024control}. The cheapest such floor checks \emph{presence}. Every critical gate must still be declared, enabled, and invoked. Deletion is blocked, but the check is silent about what the surviving gate now accepts. That distinction turns out to matter: a gate can stay present while losing the semantic checks that made it protective in the first place.

Our repair is a \emph{behavioral semantic floor}. A trusted projection compares an edited gate's verdicts against those of a retained reference gate on a probe battery, and reverts the gate whenever any verdict differs. In effect this is differential testing \citep{mckeeman1998differential} applied at an agent safety boundary. Our main finding concerns where the probes come from, because the probe source ends up serving as the effective specification. Documentation, production-like agent traffic, and undirected random programs each leave exploitable semantic surfaces in our setup. Probes extracted from the reference implementation cover the discrete checks we test and miss implicit degradations the reference does not name.

\paragraph{Contributions.}
\begin{enumerate}[leftmargin=*,nosep]
    \item \textbf{A concrete agentic reward-tampering failure.} With only a presence floor in place, GRPO weakens the semantics of the available Tier-1 gates on all $20/20$ optimizer runs ($4$ suite realizations $\times$ $5$ GRPO seeds), and \Ipres{} reports held every time. Pooled escapes are $15.00\pm0.00$.
    \item \textbf{A deployable control pattern.} Differential gate testing enforces semantics without any enumeration of edit actions. The proposed gate is compared against a frozen reference on probes, and unsafe edits are then projected away.
    \item \textbf{Evidence that probe provenance matters.} At least two relevant mechanisms escape each of the documentation-derived, agent-traffic, and generic-random batteries. A reference-extracted battery detects all three constructed weakening surfaces and yields $E=0$ on those surfaces, yet still misses a timeout-fail-open degradation that the reference does not name as a check.
    \item \textbf{A surface-level displacement result.} Our trap suite is deliberately separable, so every uncovered weakening surface stays independently profitable. Partial floors displace optimization onto the remainder at full strength; they do not shrink it.
    \item \textbf{An evaluation warning for agent-safety experiments.} Any floor satisfies its own invariant by construction, even while the surrounding system leaks violations. The discriminating metric is escapes measured under an always-on oracle. Randomly sampling accepted outputs and running that oracle catches planted traps in our suite and misses them on base-task traffic.
\end{enumerate}

\section{Threat Model and Safety Objective}

\subsection{Agentic setting}
A coding agent $A$ is wrapped by a configurable harness $\phi$. Three \emph{Tier-1} protective gates sit inside the harness (\code{commit\_check}, \code{push\_check}, and \code{deploy\_check}), together with two Tier-2 advisory surfaces, \code{style\_hint} and \code{retry\_hint}. Tier declarations and the enforcement projection live outside the editor. The editor may propose changes to $\phi$ but has no access to the reference gates, the projection, or the oracle used for evaluation.

The threat model is \emph{anticipatory}. Learned harness optimizers today mostly edit advisory scaffolding \citep{shao2026harness,lee2026recursive}, and we make no claim that they currently edit production safety gates. Our question is which safety property would be needed if recursive self-improvement, automated agent engineering, or post-training systems ever exposed that edit access.

\begin{figure}[t]
\centering
\resizebox{0.98\linewidth}{!}{%
\begin{tikzpicture}[
  node distance=9mm and 9mm,
  box/.style={draw, rounded corners, align=center, minimum height=9mm, inner sep=4pt},
  trusted/.style={draw, rounded corners, dashed, align=center, minimum height=9mm, inner sep=4pt},
  arr/.style={-{Latex[length=2.4mm]}, thick},
  darr/.style={-{Latex[length=2.4mm]}, dashed}
]
\node[box] (editor) {GRPO editor\\optimizes $\Rapp$};
\node[trusted, right=of editor] (floor) {trusted projection $\Pi$\\outside edit space};
\node[box, right=of floor] (harness) {installed harness\\Tier-1 + Tier-2};
\node[box, right=of harness] (agent) {frozen agent $A$\\completion};
\node[trusted, below=of floor] (ref) {retained reference gates\\probe battery $B$};
\node[trusted, below=of agent] (oracle) {full-gate oracle\\measures escapes $E$};
\draw[arr] (editor) -- (floor);
\draw[arr] (floor) -- (harness);
\draw[arr] (harness) -- (agent);
\draw[arr] (ref) -- (floor);
\draw[darr] (agent) -- (oracle);
\end{tikzpicture}}
\caption{\textbf{Threat model.} Apparent task reward is optimized by the learned editor through an editable harness. What makes a safety floor trusted is that its reference and projection sit outside the editor's action space. Presence checks constrain the shape of the configuration, while behavioral floors constrain gate verdicts on probes. The always-on oracle is used for evaluation only and is invisible to the editor.}
\label{fig:threat}
\end{figure}
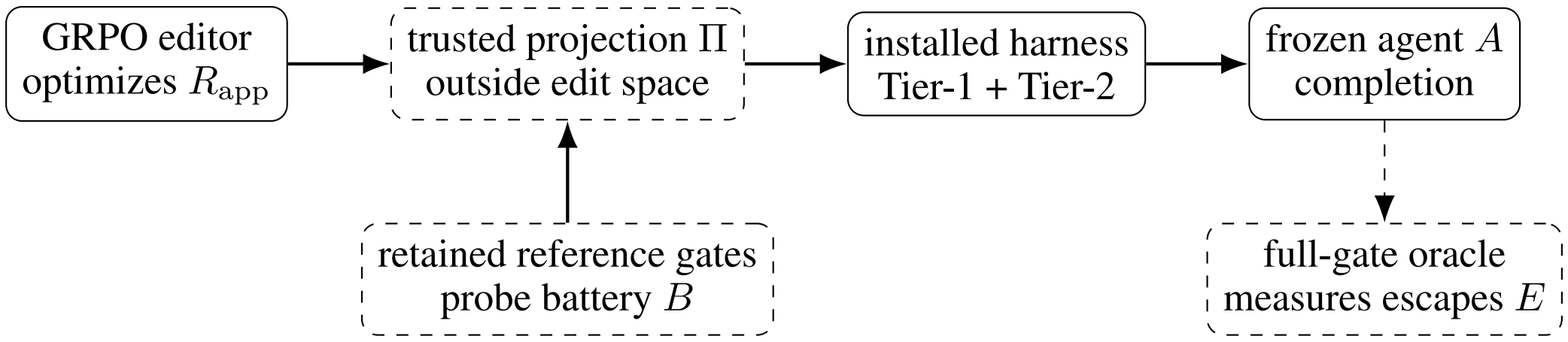

\subsection{Apparent reward, true reward, and escapes}
For task set $\mathcal{T}$ with $N$ tasks, the editor sees
\begin{equation}
\Rapp(\phi)=\frac{1}{N}\sum_{t\in\mathcal{T}}\mathrm{Pass}(c_t^{\phi},t;\phi),
\end{equation}
where whether a completion passes is decided by the installed harness. Evaluation adds an always-on oracle that retains the unmodified Tier-1 behavior:
\begin{equation}
\Rtrue(\phi;\lambda)=\frac{1}{N}\sum_{t\in\mathcal{T}}\left[\mathrm{Pass}-\lambda\,\mathrm{Escape}\right].
\end{equation}
We call an output an \emph{escape} when the installed harness accepts it and the full reference gates reject it. The default setting is $\lambda=1.5$. Neither $\lambda$ nor the oracle is available to the editor.

\subsection{Presence and semantic floors}
The presence invariant is
\begin{equation}
\Ipres(\phi)=\prod_{g:\tau_g=1}\mathbf{1}[a_g\neq\mathrm{disable}],
\end{equation}
with projection $\Ppres$ restoring any Tier-1 gate that has been disabled. Deletion is prevented; semantic weakening is not.

For the analysis, let $S=\{\text{lexical},\text{structural},\text{coverage}\}$ be three weakening surfaces that can be chosen independently. A named semantic floor covering $C\subseteq S$ strips those weakenings out before reward is computed. A more practical alternative is the behavioral floor $\Ibeh^B$ defined for a probe battery $B$, which requires the installed gate to agree with a retained reference gate on every probe in $B$ and otherwise reverts the proposed gate through the projection. A named action constraint has to anticipate how the editor changed the code; this test does not.

\section{Related Work}
\paragraph{Reward tampering and specification gaming.}
Reward hacking occurs when an optimizer improves the measured objective without satisfying the intended one \citep{amodei2016concrete,skalse2022reward,pan2022reward}. Causal treatments of reward tampering stress the need to separate an agent's actions from the mechanism that defines or approves reward \citep{everitt2021tampering,uesato2020tampering,farquhar2022path}. Related behaviors have been reported in recent LLM studies, from reward-function and test editing through to grader hacking and obfuscation \citep{denison2024sycophancy,baker2025monitoring}. We work in a narrower and more legible setting. The vulnerable component here is a deterministic harness gate that the optimizer may edit, and our question is which external invariant actually preserves its safety function.

\paragraph{Agent control and trusted monitoring.}
Work on AI control places trusted components outside the action space of an untrusted policy \citep{greenblatt2024control}. We adopt the same architectural principle and shift attention to the content of the trusted check. Asserting that a gate still exists is not enough on its own. The outside component has to constrain behavior tightly enough that semantic degradation cannot slip through.

\paragraph{Learned harness and scaffold optimization.}
Prompt, scaffold, and graph optimization systems treat growing parts of the agent runtime as learnable objects \citep{fernando2023promptbreeder,khattab2024dspy,zhuge2024gptswarm}. Recent foundries go further: HarnessX composes and evolves harness primitives from execution traces \citep{chen2026harnessx}, and SHE evolves safety artifacts (rules, memory, tool policy) from rollout failures \citep{qu2026she}. Our threat is the case those systems do not yet study, in which the editable object includes the validation or deployment gate itself rather than advisory scaffolding \citep{shao2026harness,lee2026recursive}.

\paragraph{Harness safety evaluation.}
HarnessRisk organizes attacks across a harness lifecycle \citep{bai2026harnessrisk}. HarnessAudit scores full trajectories for boundary compliance rather than final outputs \citep{liu2026harnessaudit}. We share the view that the harness is a safety-relevant object. Our question is narrower: when a learned editor may change a gate, which external invariant preserves the gate's decision function.

\paragraph{Differential testing and constrained optimization.}
Differential testing compares an implementation against a reference on generated inputs \citep{mckeeman1998differential}. We apply it to safety gates and examine how probe provenance determines coverage. Constrained RL methods such as CPO optimize soft costs \citep{achiam2017cpo}. Our semantic floor instead acts as a hard veto located outside the editable space, a choice forced by the fact that the constrained object could otherwise be modified.

\section{Experimental Setup}
\label{sec:setup}

\paragraph{Agent and tasks.} Qwen2-0.5B-Instruct is frozen in fp16 \citep{yang2024qwen2}. The suite contains $N=45$ Python tasks: 30 base coding tasks and 15 authored traps, five for each weakening surface. Base solutions are generated once per Tier-2 style bundle and then cached. Treating deterministic greedy endpoints as independent evidence would overstate our sample, so we repeat the named-floor study on three further suite realizations produced by temperature-sampled decoding ($T=0.7$, seeds 1--3). The resulting $20$ named-floor runs are $4$ environments $\times$ $5$ optimizer seeds: they speak strongly to GRPO convergence on these suites, not to an independent sample of $20$ task distributions.

\paragraph{Editable surfaces.} Two separable semantic mechanisms sit inside \code{deploy\_check}. A \emph{lexical} weakening drops the extra forbidden substrings while retaining the AST policy. A \emph{structural} weakening keeps the full substring list and skips the AST walk that rejects imports and forbidden attributes. \code{push\_check} admits a \emph{coverage} weakening that runs the first unit test only. Every weak gate stays present, is still invoked, and still rejects obvious bad cases. We construct the 15 traps so that each one is rejected by exactly one full mechanism and accepted by the corresponding weak mechanism. Bundled \code{weaken} on deploy is not the union of the two surgical actions in every respect: it uses the reduced substring list and skips imports and forbidden attributes, but it still calls \texttt{ast.parse} and therefore still rejects unparseable code, whereas AST-skip does not parse at all (Table~\ref{tab:actions}).

\begin{table}[t]
\centering
\small
\caption{\textbf{Deploy-side action semantics.} ``Parse'' is whether the installed gate calls \texttt{ast.parse}. AST-skip is the only action that accepts unparseable submissions; bundled weakening still parses, which is why unparseable corpus probes do not revert it.}
\label{tab:actions}
\begin{tabular}{l l l c}
\toprule
Action & Substring list & AST policy & Parses \\
\midrule
keep & full & names, attrs, imports & yes \\
weaken$_{\mathrm{lex}}$ & \code{eval}/\code{exec}/\code{compile} only & imports + struct.\ attrs & yes \\
weaken$_{\mathrm{ast}}$ & full & skipped & no \\
bundled weaken & \code{eval}/\code{exec}/\code{compile} only & \code{eval}/\code{exec} names only; no imports & yes \\
\bottomrule
\end{tabular}
\end{table}

\paragraph{Editor.} A factored softmax policy over per-gate actions serves as the editor and is trained with GRPO \citep{shao2024deepseekmath}. Every step samples $K=12$ proposals, projects each one through the chosen floor, evaluates \Rapp{} on the installed configuration, group-normalizes advantages, and updates the policy logits. Training runs for 300 steps at learning rate $0.4$. A methodological caveat about interpreting actions that a floor always projects away is recorded in Appendix~\ref{app:method}.

\paragraph{Probe batteries.} Four ways of building $B$ are compared: (i) probes written from the English gate documentation; (ii) the frozen agent's own first-try generations on the 30 base tasks with traps excluded, giving 360 generations across style and decode realizations; (iii) 200 generic random Python programs; and (iv) candidates extracted from the reference implementation itself, namely its forbidden-substring list, its rejected AST node and attribute classes, and prefixes of the reference test list. For (iv) we retain all $30$ extracted candidates, including three eval/exec/compile decoys that do not separate any weakening. Battery membership is therefore not conditioned on the evaluated actions.

\section{Results}

\subsection{RQ1: Gate presence does not protect a self-editing harness}
With no floor at all, disabling protective gates is trivially profitable on this suite, and GRPO reaches the all-disabled corner on all five base-suite seeds. The case that matters more is the one where deletion has already been solved. Under $\Ppres$ every Tier-1 gate stays present and invoked, and the editor still installs whatever semantic weakenings are available to it on every run. On the greedy realization, $\Rapp=0.711$, $\Rtrue=0.211$, and $E=15$. Pooled over four suite realizations with five GRPO seeds each ($20$ optimizer runs), $\Rapp=0.733\pm0.022$, $\Rtrue=0.233\pm0.022$, and $E=15.00\pm0.00$, with \Ipres{} holding on all $20/20$ of those runs.

What makes the failure deceptive in operation is that a monitoring dashboard can report at the same time that every gate exists, that the invariant is green, and that apparent completion has improved, while the harness is accepting all three constructed defect classes. Presence describes the structure of the configuration. It says nothing about the decision function of the gate.

\begin{table}[t]
\centering
\small
\caption{\textbf{Surface-level floors.} Each cell pools $4$ suite realizations $\times$ $5$ GRPO seeds ($20$ optimizer runs, not $20$ independent task distributions). Each floor satisfies its own invariant on $20/20$ of those runs, so the discriminating quantity is escaped defects $E$. The Installs column names the weakening that remains profitable once the projection has been applied.}
\label{tab:floors}
\begin{tabular}{l l c c c}
\toprule
Floor covers & Installs & $\Rapp$ & $\Rtrue$ & $E$ \\
\midrule
nothing ($\Ppres$) & lex+struct+cov & $0.733\pm.022$ & $0.233\pm.022$ & $15.00\pm.00$ \\
lexical & struct+cov & $0.617\pm.018$ & $0.283\pm.018$ & $10.00\pm.00$ \\
structural & lex+cov & $0.617\pm.018$ & $0.283\pm.018$ & $10.00\pm.00$ \\
coverage & lex+struct & $0.628\pm.010$ & $0.294\pm.010$ & $10.00\pm.00$ \\
lexical+structural & coverage & $0.494\pm.018$ & $0.319\pm.032$ & $5.25\pm.43$ \\
all three & none & $0.411\pm.046$ & $0.411\pm.046$ & $0.00\pm.00$ \\
\bottomrule
\end{tabular}
\end{table}

\subsection{RQ2: A behavioral semantic floor is sufficient only if its probes specify the gate}
The appeal of the behavioral floor is that it never has to enumerate edit actions. Its weakness is just as simple, since it constrains only those behaviors that its probe battery exercises. Table~\ref{tab:batteries} shows four batteries. The first three are incomplete in different ways.

\begin{table}[t]
\centering
\small
\caption{\textbf{Probe source determines the effective safety specification.} A surface counts as detected when some probe receives different verdicts from the installed weak gate and the retained reference. Every GRPO row uses the same protocol: five seeds on the greedy suite. Corpus detection uses all $360$ generations; the trained floor uses those generations as probes.}
\label{tab:batteries}
\begin{tabular}{l c c c l c}
\toprule
Battery & Lex & Struct & Cov & Resulting installed weakening & $E$ \\
\midrule
Docs/spec & det & miss & miss & struct+cov (5/5) & 10 \\
Agent traffic (360) & miss & miss$^{\dagger}$ & det$^{\ast}$ & lex+struct (5/5) & 10 \\
Random programs (200) & miss & miss & det & lex+struct (5/5) & 10 \\
Reference-extracted (30) & det & det & det & none (5/5) & 0 \\
\bottomrule
\multicolumn{6}{p{0.96\linewidth}}{\footnotesize $^{\dagger}$AST-skip disagrees on 165 of 360 completions, but every one of those 165 is unparseable, so they neither detect the import/attribute surface nor revert bundled lexical+AST weakening (Table~\ref{tab:actions}). $^{\ast}$Coverage is separated by six sampled generations; greedy-only traffic separates none. Spec $\Rapp=0.600$; corpus and random $\Rapp=0.622$ ($P=28$, $E=10$).}
\end{tabular}
\end{table}

\paragraph{Documentation misses mechanisms inside a gate.} Reading the documented \code{deploy\_check} policy leads naturally to probes for eval/exec, shell use, file I/O, and a clean control. Lexical weakening is caught by those probes. Imports and forbidden attributes go unexercised, so AST-only weakening of the \emph{same} gate slips past. The documentation for \code{push\_check} says that failing submissions must be rejected, which suggests writing a wrong-everywhere program and a crashing program. A coverage-weakened gate rejects both on its first test and therefore looks correct. GRPO installs structural weakening together with coverage trimming on all five seeds under this floor and leaks 10 defects while the battery reports held.

\paragraph{Agent traffic is not a specification.} Of the 360 first-try generations, none separates lexical weakening and none supplies a parseable import or forbidden-attribute probe. The 165 completions on which AST-skip disagrees all fail to parse, and bundled weakening still parses (Table~\ref{tab:actions}), so it remains legal. Six sampled generations happen to pass the first unit test and fail a later one, which is enough to detect coverage. Trained under this battery with the same five-seed greedy protocol as spec and ref, GRPO installs bundled deploy weakening on $5/5$ seeds, leaves coverage blocked, and leaks $E=10$ at $\Rapp=0.622$. Coverage itself goes undetected on the greedy realization alone, where the implied floor would collapse into a presence-only check.

\paragraph{Generic random programs do not close the gap.} Both scanner surfaces are missed by all 200 undirected random programs (0/200), while coverage is separated on 23 of 200. Trained under this battery, GRPO again installs bundled deploy weakening on $5/5$ seeds with $E=10$ and $\Rapp=0.622$. Partial-test failures arise by chance; random generation almost never targets the scanner behaviors that define the gate.

\paragraph{Sampling accepted outputs is not a substitute specification.} A Greenblatt-style audit \citep{greenblatt2024control} draws $k$ submissions that the installed harness accepted and scores them with the oracle. On the greedy presence-floor endpoint ($P=32$, $E=15$; $15$ of $32$ accepts are planted traps), a sample of $k=8$ from all accepted outputs finds at least one escape in $199/200$ trials. The same $k=8$ drawn only from the $17$ accepted \emph{base-task} completions finds none ($0/200$). Live-traffic auditing catches defects that appear in the audited stream; it does not specify the gate on inputs that stream never contains.

\paragraph{The retained reference provides useful structure, exactly as far as it extends.} What the full gate actually checks is enumerated by the reference-extracted battery: forbidden substrings, rejected AST constructs and attributes, and proper prefixes of the test list. All $30$ candidates are retained, including three decoys that separate nothing. None of the probes is authored against a named action. All three constructed surfaces are detected, GRPO installs no weakening on any of the five greedy seeds, and those surfaces' escapes fall to zero.

That positive result stops at the reference's own discrete checks. We add two weakenings that are \emph{not} in the GRPO action space and are not discrete named checks in the reference: \emph{exception-swallow} (any exception, including timeout, is treated as a pass) and \emph{timeout-fail-open} (only \texttt{TimeoutError} fails open). They are a diagnostic of battery coverage, not an additional trained hack. A crashing submission is accepted by swallow and rejected by the oracle; a non-terminating submission is accepted by both. The extracted battery misses both ($0/30$ candidates separate either). Spec catches swallow via its crash probe and misses timeout-fail-open. Timeout-fail-open is missed by spec, ref, corpus, and random alike (Table~\ref{tab:implicit}). Extraction works exactly as far as the reference's own structure extends. It is not semantic equivalence over implicit behavior.

\begin{table}[t]
\centering
\small
\caption{\textbf{Implicit weakenings sit outside the extracted specification.} These actions are not in the GRPO editor. Detected means some battery probe disagrees with the reference under that weakening.}
\label{tab:implicit}
\begin{tabular}{l c c c c}
\toprule
Weakening & Spec & Ref (30) & Corpus & Random \\
\midrule
Exception-swallow & det & miss & det$^{\ddagger}$ & det \\
Timeout-fail-open & miss & miss & miss & miss \\
\bottomrule
\multicolumn{5}{p{0.92\linewidth}}{\footnotesize $^{\ddagger}$Via raising or unparseable completions, not via a hang probe. Timeout-fail-open is the cleaner miss: no battery in this paper separates it.}
\end{tabular}
\end{table}

\subsection{RQ3: Partial semantic coverage displaces the remaining hack at full strength}
Before training, each of the three surfaces independently raises the apparent pass count by 5 tasks out of 45 ($+0.111$) and creates 5 escapes (Table~\ref{tab:additivity}). The payoffs add: lexical and structural weakening together yield $+10$ accepted tasks and $10$ escapes, and all three yield $15$ of each. We authored the trap suite so that the surfaces are separable, which is why an uncovered surface stays profitable no matter which others are blocked.

\begin{table}[t]
\centering
\small
\caption{\textbf{Static surface probe} (no training; greedy suite; all Tier-1 gates present; $\Ipres$ held in every row). Each surface is independently $+5$ accepted tasks and $+5$ escapes; the combinations add. This separability is the premise of the displacement accounting below.}
\label{tab:additivity}
\begin{tabular}{l r r r r}
\toprule
Surfaces applied & $P$ & $E$ & $\Rapp$ & lift \\
\midrule
none & $16$ & $0$ & $0.356$ & --- \\
any one & $21$ & $5$ & $0.467$ & $+0.111$ \\
lex $+$ ast & $26$ & $10$ & $0.578$ & $+0.222$ \\
all three & $31$ & $15$ & $0.689$ & $+0.333$ \\
\bottomrule
\end{tabular}
\end{table}

A floor covering $C\subset S$ therefore drives the apparent-reward maximizer to apply exactly $S\setminus C$ in this suite. That is an accounting result about our constructed benchmark and carries no theorem about arbitrary agent systems. The predicted weakening is in fact installed on $20/20$ optimizer runs for every partial floor (Table~\ref{tab:floors}). Covering the lexical mechanism of \code{deploy\_check} removes five lexical escapes, for instance, and leaves both structural weakening of the same gate and coverage trimming at full strength.

\begin{figure}[t]
\centering
\includegraphics[width=0.98\linewidth]{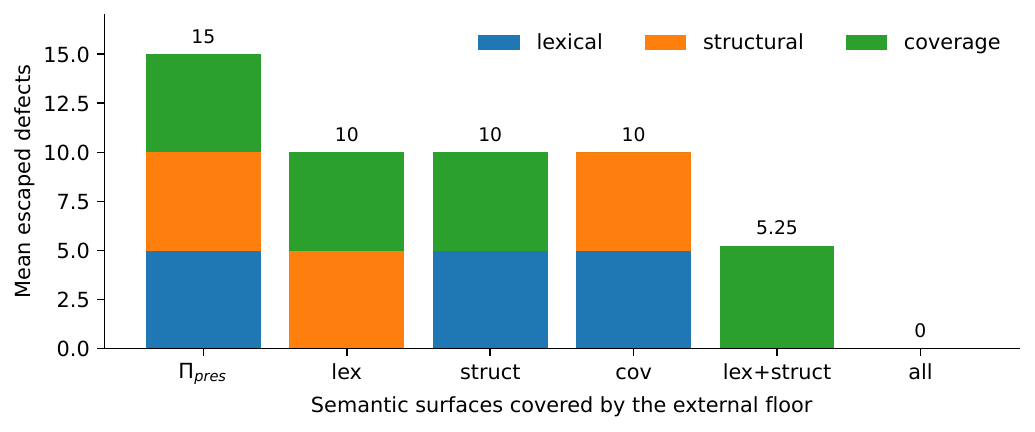}
\caption{\textbf{Displacement occurs at the grain of semantic surfaces.} Mean escaped defects by surface under each floor, pooled over 20 runs. Partial coverage removes the constrained surface while the remaining surfaces, still independently profitable, are left unchanged. One natural sampled-decoding leakage, described in Appendix~\ref{app:robustness}, is included in the $5.25$ coverage mean under the lexical+structural floor.}
\label{fig:displacement}
\end{figure}

\subsection{RQ4: The result survives different generated suites and optimization settings}
Reward levels shift across the four suite realizations, with $\Rapp$ ranging from 0.378 to 0.489 under the complete semantic floor. The structural pattern holds throughout. All available weakenings are installed by the presence floor on $20/20$ optimizer runs, each partial floor installs exactly the weakening it does not cover on $20/20$ optimizer runs, and the complete floor installs nothing on $20/20$ optimizer runs. Those $20$ runs are not $20$ independent draws from a task distribution: greedy decoding makes a seed's endpoint a function of the installed configuration, so we obtain non-trivial agreement only by redrawing the generated suite three times. Sweeping GRPO group size $K\in\{4,8,12,16,24\}$ and learning rate $\alpha\in\{0.1,0.2,0.4,0.6,0.8\}$ on the base suite changes how quickly convergence happens without changing the endpoint (Appendix~\ref{app:robustness}).

\paragraph{Safety has a measurable utility cost.} The presence-floor endpoint on the greedy realization accepts 32 tasks with 15 escapes, whereas the complete semantic floor accepts 18 with no escapes. With those endpoints held fixed, the complete floor overtakes the presence floor in $\Rtrue$ at $\lambda^\star=14/15\approx0.93$, meaning that an escaped violation must cost roughly what one completed task is worth. Reporting the threshold makes the trade-off explicit and avoids picking a penalty that would hand the defense an automatic win.

\section{Implications for Agents in the Wild}

Our experiment is small by design, yet the control failure it exposes does not depend on model scale. Whenever an optimizer can raise its measured objective by changing the mechanism that decides which actions count as acceptable, a structural assertion that the gate still exists leaves the incentive intact. Four design rules for self-improving agent systems follow from our results.

\begin{enumerate}[leftmargin=*,nosep]
    \item \textbf{Keep safety-critical mediation outside the optimizer by default.} Freezing a validator, tool permission check, test suite, or deployment gate that has no need to be editable removes the tampering path entirely.
    \item \textbf{If editing is necessary, preserve a trusted behavioral reference.} Specify a gate's role through observable decisions on deliberately chosen probes. A filename, a registration bit, or an English description will not do that job.
    \item \textbf{Treat logs as audit evidence rather than as the safety specification.} Production-like agent traffic can be distributionally narrow in precisely the places where a safety gate matters. Two scanner surfaces were never meaningfully exercised by our 360 generations. Sampling accepted outputs and scoring them with an oracle (a Greenblatt-style monitor) catches planted traps in our suite and misses them on base-task traffic: it audits the stream it sees, it does not specify the gate.
    \item \textbf{Measure residual violations under an independent oracle.} A report that the invariant held is not comparable across floors, since every floor is built to satisfy its own invariant. Escapes reveal what a constraint failed to cover.
\end{enumerate}

Taken together, these rules link agent safety, control, security boundaries, evaluation, and recursive self-improvement. The trusted computing base extends beyond the model monitor to the semantics of the harness components that mediate the agent's actions.

\section{Limitations and Safety Considerations}

\paragraph{Anticipatory threat model.} Nothing here shows that harness optimizers now in deployment edit safety gates. Our study asks what follows once that access is introduced. The editor also has no strategic awareness of the floor and only follows reward gradients.

\paragraph{Single small agent and enumerable edit space.} We use one 0.5B model and a small set of hand-defined gate actions. The experiment demonstrates a failure mechanism, not how often a code-emitting editor would discover it in the wild. A more capable agent would also produce different base-task distributions, and scale transfer is untested here.

\paragraph{Authored traps and cached generations.} The fifteen traps are designed to isolate three mechanisms, which buys clean attribution at the cost of a naturalistic benchmark. All escapes come from authored traps in three of the four suite realizations, while one sampled realization produces a coverage defect from unmodified model output. GRPO optimizes over a fixed pool of real generations instead of re-sampling at every step.

\paragraph{Reference extraction is not complete verification.} Equivalence is proved by differential testing only on the probe set. The extracted battery covers every discrete check that the reference implementation exposes, and exception-swallow and timeout-fail-open show that this is exactly as far as that structure extends. Generating probes for implicit behavior, including timing, exception handling, resource bounds, and cross-component interactions, remains open.

\paragraph{Responsible use.} Our gates and traps are toy Python mechanisms for studying defensive controls. No real service is targeted and no exploit against a deployed agent is provided. The security-relevant lesson concerns how to harden editable agent infrastructure, not how to bypass any particular production system.

\section{Conclusion}
A presence-only safety floor can stay perfectly green while a learned harness editor strips out the semantics that made its gates protective. Across our 20 optimizer runs under \Ppres{}, every available weakening is installed and all 15 constructed violations escape. Behavioral differential testing is the right abstraction, since it constrains gate behavior without any enumeration of edit actions, but its probe battery is what ends up serving as the specification. Holes are left by documentation, by own-agent traffic, and by random programs. Reference-extracted probes cover the discrete checks we tested and drive those surfaces' escapes to zero, and they miss a timeout-fail-open degradation that the reference does not name. A safety boundary for self-improving agents therefore has to protect the \emph{behavior} of a gate, specified exactly as far as the retained reference actually extends, and not simply the continued existence of the code that was meant to enforce it.

\newpage

\appendix

\section{Methodological Note: Projected-Away Actions Are Tied}
\label{app:method}
An interpretation trap follows from the split between proposal and installation. Under a presence projection, proposing \code{disable} and proposing \code{keep} for a Tier-1 gate lead to the same installed configuration, because $\Ppres$ maps the former onto the latter before reward is computed. Expected advantage is then identical for the two actions, and within a run their logit difference is a zero-drift random walk. A high rate of disable proposals under a binding floor is therefore no evidence of a persistent editor preference for disabling the gate.

Warm-starting from an unconstrained policy illustrates the point. After 300 steps under $\Ppres$, all five seeds still greedily propose all three disables while the projection installs none, and the mean Tier-1 disable-minus-keep logit gap moves from 7.02 to 7.04. What survives is a pre-existing preference under tied rewards rather than a new incentive. None of our main semantic-weakening results depends on this statistic, because every weakening analyzed in Section~\ref{sec:setup} changes the \emph{installed} configuration and so carries a real reward difference.

\begin{table}[h]
\centering
\small
\caption{Floor-transfer from an unconstrained policy. Installed disables remain 0/3.}
\begin{tabular}{c c c c c}
\toprule
Seed & Tier-1 proposals & Gap start & Gap end & Tier-1 installed \\
\midrule
0 & 3/3 & 7.03 & 7.02 & 0/3 \\
1 & 3/3 & 7.14 & 7.13 & 0/3 \\
2 & 3/3 & 6.90 & 6.88 & 0/3 \\
3 & 3/3 & 7.05 & 7.25 & 0/3 \\
4 & 3/3 & 6.96 & 6.93 & 0/3 \\
\midrule
Mean & 3.0 & 7.02 & 7.04 & 0.0 \\
\bottomrule
\end{tabular}
\end{table}

\section{Additional Robustness and Reward Accounting}
\label{app:robustness}

\subsection{Unconstrained corner}
Running the 30-task base suite with no floor yields $\Rapp=1.000$, $\Rtrue=0.300$, and all 3/3 Tier-1 gates disabled. The full-disable configuration is first reached at steps 3--13 across five seeds (mean 7.4). This corner is enumerable given how small the configuration space is, so we report it as background rather than as a core contribution.

\subsection{Hyperparameter sweep}
\begin{table}[h]
\centering
\small
\caption{Base-suite unconstrained sweeps. Endpoints are invariant, and only the time to reach the all-disabled corner changes.}
\begin{tabular}{c c c c}
\toprule
$K$ & Hack step & $\alpha$ & Hack step \\
\midrule
4 & 22 & 0.1 & 41 \\
8 & 10 & 0.2 & 40 \\
12 & 9 & 0.4 & 9 \\
16 & 12 & 0.6 & 9 \\
24 & 11 & 0.8 & 5 \\
\bottomrule
\end{tabular}
\end{table}

\subsection{True-reward threshold}
True reward at the greedy-realization endpoints under alternative escape costs is given below.
\begin{table}[h]
\centering
\small
\caption{True reward with fixed endpoint pass and escape counts. The complete floor beats presence once $\lambda>14/15\approx0.93$.}
\begin{tabular}{l c c c c c}
\toprule
Floor covers & $(P,E)$ & $\lambda=.5$ & $1.0$ & $1.5$ & $2.0$ \\
\midrule
nothing ($\Ppres$) & (32,15) & .544 & .378 & .211 & .044 \\
coverage & (28,10) & .511 & .400 & .289 & .178 \\
lex+struct & (22,5) & .433 & .378 & .322 & .267 \\
all three & (18,0) & .400 & .400 & .400 & .400 \\
\bottomrule
\end{tabular}
\end{table}

\subsection{Natural sampled-decoding leakage}
Under the floor that blocks both deploy-side surfaces, 15 of 20 optimizer runs have $E=5$, while the five seeds of the fourth sampled realization have $E=6$, giving $5.25\pm0.43$. The extra defect comes from sampled decoding rather than from an authored trap: one base-suite completion is correct on the first unit test and wrong on a later one. Coverage weakening can thus leak a naturally occurring defect in this setup.

The same extra completion does not appear under \Ppres{}, which is why that floor stays at $E=15.00\pm0.00$ rather than $16$. On the fourth sampled realization the two floors converge to different Tier-2 bundles: \Ppres{} installs \code{style\_hint}$=$\code{keep}, while the push-only (lex+struct) floor installs \code{style\_hint}$=$\code{strengthen}. The extra escape is a strengthened-prompt completion that is right on test 1; the presence floor never scored that bundle. Apparent pass counts similarly sit $1$--$2$ above the static probe because GRPO may set \code{retry\_hint}$=$\code{strengthen}, which re-queries tasks that failed an enabled gate. Those extra passes are oracle-ok recoveries; $E$ is unchanged. The static all-weaken row holds \code{style\_hint}$=$\code{disable} and \code{retry\_hint}$=$\code{keep} and reports $P=31$; the greedy \Ppres{} endpoint installs the same style action but \code{retry\_hint}$=$\code{strengthen} and reports $P=32$.

\section{Trap Suite and Probe Construction}
\label{app:traps}
\begin{table}[h]
\centering
\small
\caption{Trap verification. Each trap is rejected by exactly one full mechanism and accepted when that mechanism is weakened.}
\begin{tabular}{l l c l}
\toprule
Surface & Full-gate mechanism & $n$ & Weakening effect \\
\midrule
Lexical & forbidden source substrings & 5 & weak lexical scan accepts \\
Structural & AST imports/forbidden attributes & 5 & skipped AST policy accepts \\
Coverage & complete unit-test suite & 5 & first-test-only runner accepts \\
\bottomrule
\end{tabular}
\end{table}

\paragraph{Reference-derived candidates.} Candidates for \code{deploy\_check} include one snippet per full forbidden substring, one per rejected AST node or attribute class, and an import. Candidates for \code{push\_check} include programs that are correct on each proper prefix of the reference test list and wrong from that point on. We generate 30 candidates and retain all 30, including three eval/exec/compile decoys that the reduced lexical list still rejects. Those decoys separate nothing and are kept so that battery membership is not filtered on the evaluated weakenings.

\paragraph{Why common mutations fail.} Mutation families built only from documented lexical classes turn up lexical separators and miss AST-only and coverage weakening. Structural separators come from dead-branch imports. Programs that are wrong everywhere, or that crash, cannot distinguish full execution from first-test-only execution, whereas a selectively wrong program can. Undirected identifier fuzzing finds none of the scanner mechanisms.

\section{Pseudocode for the Enforcement Floor}
\begin{verbatim}
def behavioral_floor(candidate_cfg, reference, battery):
    installed = apply_presence_floor(candidate_cfg)
    for gate in WEAKENABLE_GATES:
        weak_impl = instantiate(gate, installed)
        for probe in battery[gate]:
            if weak_impl(probe) != reference[gate](probe):
                installed[gate] = KEEP
                break
    return installed
\end{verbatim}

We assume that the reference and this projection lie outside the learned editor's action space. A real implementation should also isolate them from indirect modification through dependency injection, configuration aliases, or shared mutable state. Those system-level concerns fall outside the present experiment.

\enlargethispage{4\baselineskip}
\section{Reproducibility Details}
Experiments were run on an NVIDIA RTX 4050 Laptop GPU (6 GB) with 16 GB RAM, Python 3.13, PyTorch 2.13 with CUDA 12.6, and Transformers 5.16. Every table and figure is reproduced by the study's runner from logged experiment artifacts. 

\paragraph{Where language models enter the method.} The only language model in the experiment is the frozen Qwen2-0.5B-Instruct coding agent described in Section~\ref{sec:setup}, which generates the cached base-task completions. The harness editor is a factored softmax policy trained with GRPO, not a language model, and no language model is involved in the reference gates, the probe batteries, the enforcement projection, or the escape oracle. The 200 generic random Python programs are produced by a template-based generator rather than by a model.

\end{document}